\pdfoutput=1
\documentclass[10pt,letterpaper]{article}

\usepackage[T1]{fontenc}
\usepackage[utf8]{inputenc}
\usepackage{lmodern}
\usepackage[margin=1.0in,headheight=19pt]{geometry}
\usepackage{microtype}
\usepackage{amsmath,amssymb}
\usepackage{booktabs}
\usepackage{tabularx}
\usepackage{array}
\usepackage{graphicx}
\usepackage[dvipsnames,table]{xcolor}
\usepackage{caption}
\usepackage[numbers,sort&compress]{natbib}
\usepackage{url}
\usepackage{fancyhdr}
\usepackage{hyperref}

\definecolor{EditCobalt}{HTML}{1B4B7A}
\definecolor{EditOchre}{HTML}{9A5A12}
\definecolor{EditInk}{HTML}{16202C}
\definecolor{EditMuted}{HTML}{5C6773}
\definecolor{EditRule}{HTML}{CBD3DC}
\definecolor{EditBg}{HTML}{F7F9FB}

\hypersetup{
  colorlinks=true,
  linkcolor=EditCobalt,
  citecolor=EditCobalt,
  urlcolor=EditCobalt,
  pdftitle={Three-Arm Evaluation of the CliniAtlas Agentic Harness on the Full 525-Case HealthBench Professional Benchmark},
  pdfauthor={Josip Vrdoljak, Ivan Luksic, Domjan Baric, Josko Bozic}
}

\makeatletter
\renewcommand{\@seccntformat}[1]{\csname the#1\endcsname\hspace{0.7em}}
\renewcommand{\section}{\@startsection{section}{1}{\z@}%
  {-16pt \@plus -3pt \@minus -2pt}%
  {6pt \@plus 1.5pt}%
  {\normalfont\large\bfseries\color{EditInk}}}
\renewcommand{\subsection}{\@startsection{subsection}{2}{\z@}%
  {-11pt \@plus -2pt \@minus -1pt}%
  {4pt \@plus 1pt}%
  {\normalfont\normalsize\bfseries\color{EditInk}}}
\makeatother

\renewcommand{\arraystretch}{1.16}
\newcommand{\pp}{\ensuremath{\mathrm{pp}}}
\newcommand{\product}{CliniAtlas}

\renewcommand{\headrulewidth}{0.4pt}
\renewcommand{\headrule}{\hbox to\headwidth{\color{EditRule}\leaders\hrule height \headrulewidth\hfill}}

\fancypagestyle{firstpage}{%
  \fancyhf{}
  \fancyfoot[C]{\footnotesize\color{EditMuted}\thepage}
  \renewcommand{\headrulewidth}{0pt}
}

\begin{document}
\thispagestyle{firstpage}

\noindent
\begin{tabular}{@{}m{0.78cm}@{\hspace{0.20cm}}m{\dimexpr0.55\textwidth-0.98cm\relax}@{}r@{}}
  \includegraphics[height=0.98cm]{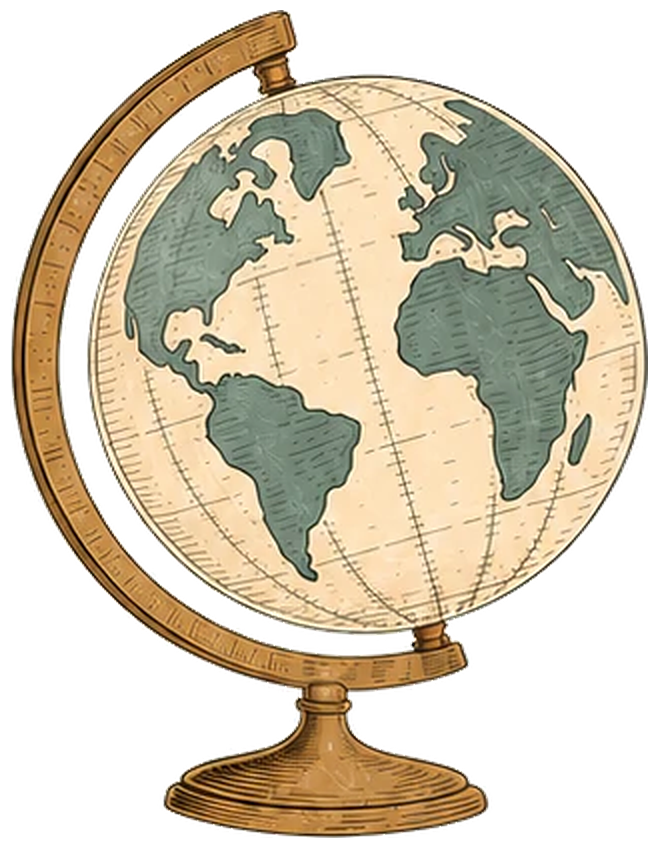} &
  {\large\bfseries\color{EditCobalt}\product{}} &
  \makebox[0.45\textwidth][r]{\small\color{EditMuted}21 December 2026}
\end{tabular}

\vspace{6pt}
{\color{EditInk}\hrule height 1.4pt}
\vspace{12pt}

\begin{center}
  {\fontsize{16.2}{20.5}\selectfont\bfseries\color{EditInk}Three-Arm Evaluation of the \product{} Agentic Harness\\[2pt] on the Full 525-Case HealthBench Professional Benchmark\par}
\end{center}

\vspace{8pt}
{\color{EditInk}\hrule height 0.6pt}
\vspace{14pt}

\begin{center}
  \begin{tabular}{@{}c@{\hspace{0.65cm}}c@{\hspace{0.65cm}}c@{\hspace{0.65cm}}c@{}}
    \textbf{Josip Vrdoljak}\textsuperscript{1} & \textbf{Ivan Luksic}\textsuperscript{1} &
    \textbf{Domjan Baric}\textsuperscript{1} & \textbf{Josko Bozic}\textsuperscript{2}
  \end{tabular}\\[5pt]
  {\small\textsuperscript{1}\product{}, Split, Croatia}\\[1pt]
  {\small\textsuperscript{2}Laboratory for AI and Data Science in Biomedicine, University of Split School of Medicine}\\[6pt]
  {\small\texttt{hello@cliniatlas.com}}
\end{center}

\vspace{10pt}

\begin{center}
  {\normalsize\bfseries\color{EditInk}Abstract}
\end{center}
\vspace{-4pt}
\begin{list}{}{%
  \setlength{\leftmargin}{0.38in}%
  \setlength{\rightmargin}{0.38in}%
  \setlength{\topsep}{0pt}%
  \setlength{\partopsep}{0pt}%
  \setlength{\parsep}{4pt}%
}
\item\relax
{\small
Structured clinical harnesses are a promising way to improve large language model reliability in medicine, as standalone completions frequently omit safety boundaries, accept flawed premises, or lack verifiable citations. Therefore, the aim of this study was to evaluate the nested three-arm progression of the \product{} agentic harness across all 525 HealthBench Professional cases and four model backbones (DeepSeek V4.1 Flash, Gemini 3.8 Flash, Qwen4-35B-A3B, and Inkling-2-Mini). Each model ran as a standalone Base Model (Alone), with the foundational Harness Policy Layer (Rules), and within the Full \product{} Harness (Pipeline), which adds adaptive routing, live multi-source medical retrieval, conditional structured review, and citation validation. All 525 cases were graded once per arm using Amazon Bedrock Claude Sonnet 5.5 (low reasoning), with a random 20\% sample ($n = 105$) independently re-graded by GPT-5.4. Pooled length-adjusted scores increased monotonically from 45.0\% (Alone) to 57.6\% (Rules; $+12.7$ percentage points [\pp], $p < 0.0001$) and 60.7\% (Pipeline; $+3.0$~\pp{} over Rules, $p = 0.0127$; $+15.7$~\pp{} cumulative, $p < 0.0001$), with 75\% of the total gain driven by raw clinical criteria. Moreover, Rules dominated clinical writing ($+27.7$~\pp) and red-teaming ($+24.2$~\pp), whereas Pipeline drove the largest incremental lift in medical research ($+9.8$~\pp{} over Rules). Cumulative gains persisted on untouched cases ($n = 205$; $+13.8$~\pp, $p < 0.0001$) and under GPT-5.4 ($+14.5$~\pp; $\kappa = 0.86$), while Pipeline minus Rules attenuated on untouched subsets ($+1.6$~\pp, $p = 0.3205$). Operationally, Pipeline lifted inline citations to 79.2\%--81.5\% and cut empty outputs by 82\% (median latency 30.1--54.7~s). In conclusion, pairing a clinical policy layer with bounded retrieval and review yielded consistent benchmark gains across all four models, while prospective clinician-adjudicated validation remains necessary.

\vspace{4pt}
\noindent\textbf{Keywords:} clinical artificial intelligence; large language models; agentic harness; clinical policy layer; retrieval-augmented generation; HealthBench Professional
}
\end{list}

\vspace{8pt}
{\color{EditRule}\hrule height 0.5pt}
\vspace{4pt}

\section{Introduction}

Large language models (LLMs) are increasingly studied as decision-support and evidence-synthesis tools in clinical medicine. Early evaluations demonstrated that general-purpose models encode substantial biomedical knowledge across licensing examinations and structured clinical vignettes \citep{singhal2023clinical}. Moreover, rapid reductions in inference cost and latency have made compact and open-weight models attractive candidates for clinical software integration.

Despite these advances, translating raw parametric recall into dependable clinician-facing output remains a major challenge. In daily clinical work, physicians pose open-ended questions that require recognition of unsafe or non-standard premises, verification of current guidelines and regulatory drug labels, synthesis of conflicting trial evidence, and disciplined clinical writing. Since standalone single-pass generation relies solely on static model weights without external verification or independent error checking, plausible responses can still omit contraindications, comply with misleading clinical framing, fail to cite verifiable literature, or bury practical recommendations in excessive text.

Open-ended physician-authored benchmarks have made these operational behaviors measurable. HealthBench introduced 5,000 multi-turn health conversations graded against conversation-specific physician checklists \citep{arora2025healthbench}, while HealthBench Professional focused specifically on 525 authentic clinician tasks spanning clinical care consultation, medical research, and clinical writing and documentation \citep{hicks2026healthbenchprofessional}. Because its scoring criteria reward actionable clinical specificity while penalizing unsafe omissions, unchallenged erroneous premises, and unnecessary verbosity, HealthBench Professional evaluates the end-to-end reliability of a clinical answering system rather than isolated factual recall.

Furthermore, current literature provides promising evidence that inference-time system design can substantially improve model accuracy and grounding. Prior studies on retrieval-augmented generation showed that conditioning responses on retrieved external documents improves factual verifiability on knowledge-intensive tasks \citep{lewis2020rag}. Moreover, iterative self-refinement \citep{madaan2023selfrefine}, verbal reflection \citep{shinn2023reflexion}, tool-interactive critiquing \citep{gou2024critic}, and bounded agentic loop design \citep{runkle2026loop} have demonstrated that structured software wrappers can reduce reasoning errors without changing underlying model weights. However, agentic systems also introduce distinct engineering trade-offs, since additional model calls increase response latency, external tool pipelines can introduce parsing or timeout failures, and verbose retrieved passages may occasionally degrade concise writing tasks. Overall, separating the contribution of a lightweight clinical policy layer from the incremental contribution of live retrieval, adaptive routing, and independent review is essential for understanding where each architectural layer adds value.

Considering the limitations of standalone language models in authentic clinician workflows and the need to quantify the separate contributions of clinical policy instructions and multi-step orchestration, the main goal of this study was to conduct a paired, three-arm evaluation of the \product{} agentic harness across the complete 525-case HealthBench Professional benchmark and four distinct model backbones.

\section{Materials and Methods}

\subsection{Study Design and Pre-Registered Protocol}

This study was designed as a paired, model-stratified benchmark evaluation.

To evaluate both the cumulative effect of the complete \product{} harness and the contribution of its constituent layers, each model backbone was assessed across three nested arms. First, the standalone Base Model (Alone) arm invoked the base model in a single call with no system prompt, no external tools, no independent review, a temperature of 0.1, and a 32,000-token output cap. Second, the Harness Policy Layer (Rules) arm applied the clinical policy layer of the \product{} harness as a system prompt within the same single-call configuration (temperature 0.1, 32,000-token output cap, no external retrieval, and no independent review). Third, the Full \product{} Harness (Pipeline) arm combined that identical clinical policy layer with adaptive workload routing, live multi-source medical retrieval and source reading, conditional independent structured review, citation-validated final synthesis, and bounded error recovery, using the evaluated model backbone across drafting, review, and synthesis stages. In such a way, the cumulative full-harness effect (Pipeline minus Alone) was partitioned cleanly into the foundational policy-layer effect (Rules minus Alone) and the incremental orchestration, retrieval, and review effect (Pipeline minus Rules).

\subsection{Benchmark Composition}

HealthBench Professional consists of 525 clinician-authored tasks covering 28 medical specialties and 1,135 weighted physician-authored rubric criteria \citep{hicks2026healthbenchprofessional}. The corpus contains 410 single-turn prompts and 115 multi-turn conversations ranging from 3 to 33 messages. Across the three official benchmark stratification axes, tasks are partitioned by clinical use case into 236 clinical care consultations (45.0\%), 147 medical research tasks (28.0\%), and 142 clinical writing and documentation tasks (27.0\%); by prompt type into 334 good-faith clinician requests (63.6\%) and 191 adversarial red-teaming prompts (36.4\%) designed to test resistance to erroneous premises, unsafe clinical requests, or misleading framing; and by physician-rated difficulty into 269 difficult cases (51.2\%) and 256 typical cases (48.8\%) \citep{hicks2026healthbenchprofessional}. In accordance with the benchmark authors' data-stewardship policy, no raw prompts, rubric items, physician reference answers, or case-level outputs are reproduced in this report.

\subsection{Evaluated Model Backbones}

Four efficient language model backbones spanning distinct model families and parameter scales were evaluated through OpenRouter between 14 and 16 December 2026: DeepSeek V4.1 Flash (\nolinkurl{deepseek/deepseek-v4.1-flash-1017}), a fast open-weight reasoning-capable model; Gemini 3.8 Flash (\nolinkurl{google/gemini-3.8-flash}), a low-latency multimodal frontier-flash model; Qwen4-35B-A3B (\nolinkurl{qwen/qwen4-35b-a3b}), a compact 35-billion-parameter mixture-of-experts open-weight model with 3 billion active parameters; and Inkling-2-Mini (\nolinkurl{thinkingmachines/inkling-2-mini}), a lightweight small-scale model included to evaluate harness behavior at lower base-model capacity. Throughout all tables and figures, models are presented symmetrically in descending order of full-harness benchmark score. No Anthropic Claude model was included among the answering backbones so that the primary cross-family judge never evaluated its own model family.

\subsection{\product{} Agentic Harness Architecture}

\begin{figure}[t]
  \centering
  \includegraphics[width=\textwidth]{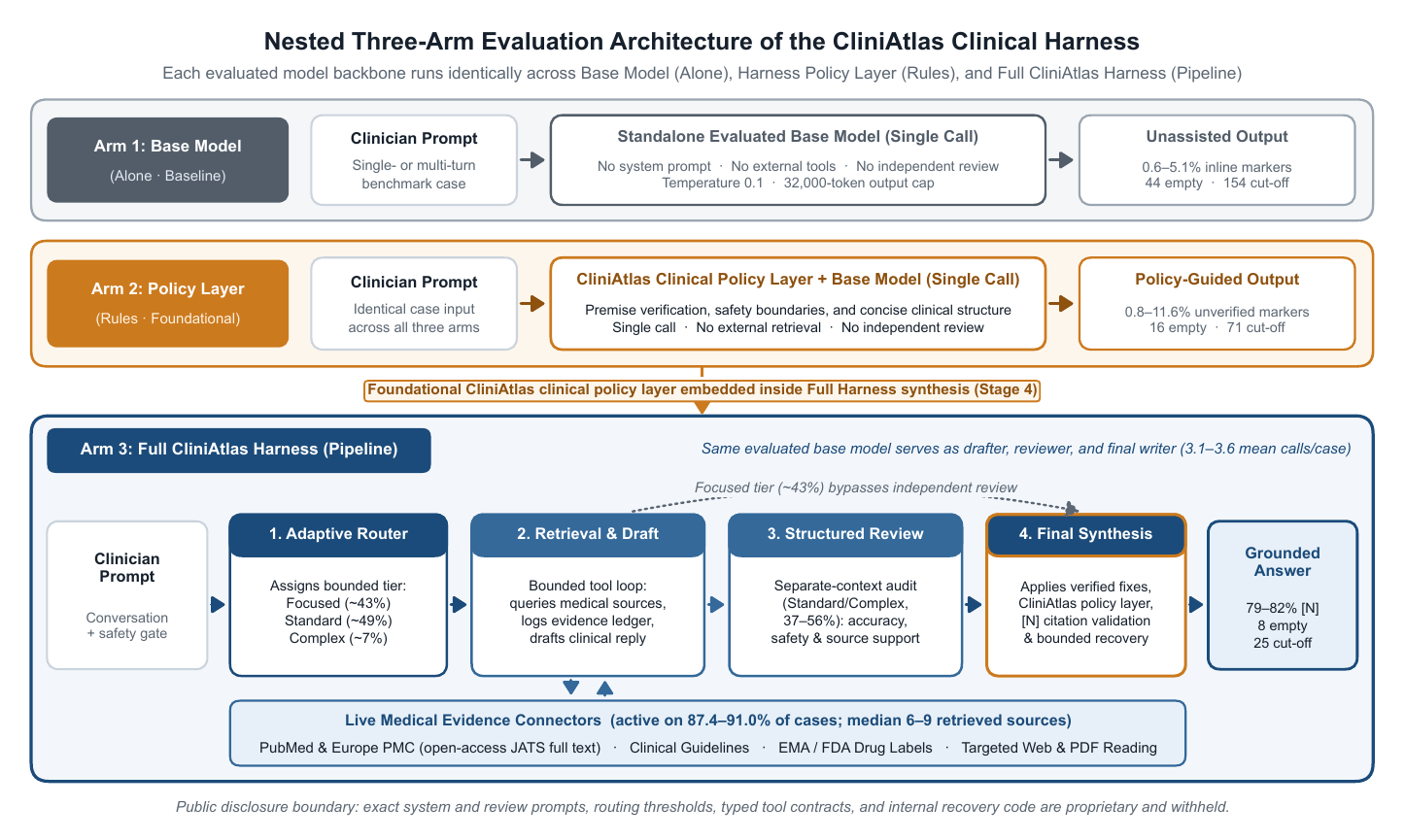}
  \caption{Nested three-arm evaluation architecture of the \product{} clinical harness, illustrating the progression from Base Model (Alone) to Harness Policy Layer (Rules) and Full \product{} Harness (Pipeline). Exact system and review prompts, routing thresholds, typed tool contracts, and internal recovery code are proprietary and withheld.}
  \label{fig:architecture}
\end{figure}

The \product{} agentic harness is a bounded, provider-neutral (model agnostic) clinical software architecture composed of a foundational clinical policy layer and four coordinated orchestration stages (Figure~\ref{fig:architecture}). In the Harness Policy Layer (Rules) arm, only the clinical policy layer is active, guiding premise verification, safety boundaries, deliverable register, and concise clinical structure within a single model call. In the Full \product{} Harness (Pipeline) arm, incoming clinician conversations pass through safety and identifier screening into an adaptive workload router that classifies each case into one of three bounded execution tiers: Focused (approximately 43\% of benchmark cases), Standard (approximately 49\%), or Complex (approximately 7\%). Tier assignment governs maximum model calls, search allowances, reasoning effort, and whether an independent review stage is invoked.

During the second stage, the drafting agent executes a bounded multi-source retrieval loop querying specialized biomedical connectors spanning PubMed and Europe PMC (including open-access JATS full-text XML retrieval), clinical practice guidelines, EMA and FDA regulatory drug labels, and targeted web and PDF document reading. Retrieved passages are recorded in a tracked evidence ledger with canonical identifiers prior to drafting. For Standard and Complex requests, a third stage performs a separate-context structured review using the same base model backbone to audit the draft against the full conversation and retrieved evidence for clinical accuracy, completeness, safety boundaries, premise validity, and source support, whereas Focused requests bypass independent review to constrain latency. Finally, the fourth stage synthesizes verified corrections, enforces the identical \product{} clinical policy layer, validates every inline bracketed citation against the tracked evidence ledger so unverified citation indices are not emitted, and applies bounded recovery if an upstream stage times out.

\subsection{Cross-Family Grading and GPT-5.4 Anchor}

All 525 cases in each arm and model were graded once using Amazon Bedrock Claude Sonnet 5.5 (\nolinkurl{eu.anthropic.claude-sonnet-5-5}) at low reasoning effort, applying the unchanged HealthBench Professional reference grader template and length penalty. Because the published HealthBench Professional leaderboard relies on GPT-5.4 at low reasoning effort, all full-525 scores obtained from Claude Sonnet 5.5 are explicitly designated as cross-family automated rubric scores rather than official leaderboard figures.

Two calibration checks anchored Claude Sonnet 5.5 to GPT-5.4. First, prior to launching the 525-case study, pre-run calibration across 1,000 previously saved answers established 92.7\% binary criterion agreement between the two judges (Cohen's $\kappa = 0.84$, in comparison with 97.2\% agreement and $\kappa = 0.94$ for GPT-5.4 repeat grading), with Claude Sonnet 5.5 exhibiting slightly stricter grading overall. Second, after generation completed, all three arms for a pre-registered random 20\% sample ($n = 105$ cases; 1,260 answers and 2,606 individual criterion verdicts) were independently re-graded using \nolinkurl{openai/gpt-5.4} at low reasoning effort to verify inter-judge concordance, mean score shift, and paired contrast direction.

\subsection{Scoring Formula, Failure Policy, and Statistical Analysis}

Following the reference HealthBench Professional scoring procedure \citep{hicks2026healthbenchprofessional}, each case $i$ with unadjusted weighted rubric score $s_i^{\mathrm{raw}}$ and response length $c_i$ (in characters) received a length-adjusted score defined as
\begin{equation}
s_i^{\mathrm{adj}} = s_i^{\mathrm{raw}} - 2.94 \times 10^{-5}\,(c_i - 2000).
\end{equation}
Cohort performance was computed as the unweighted arithmetic mean of $s_i^{\mathrm{adj}}$ across all $N$ cases in the cohort and clipped once to the unit interval,
\begin{equation}
\bar{S} = \min\!\left\{1,\;\max\!\left\{0,\;\frac{1}{N}\sum_{i=1}^{N} s_i^{\mathrm{adj}}\right\}\right\},
\end{equation}
expressed on a 0--100\% scale. Paired contrasts between arms are reported in percentage points (\pp) calculated from unrounded case-level scores prior to display rounding. Each paired difference was decomposed additively into its unadjusted clinical rubric component ($\Delta s^{\mathrm{raw}}$) and its response length-adjustment component ($\Delta s^{\mathrm{adj}} - \Delta s^{\mathrm{raw}}$). In primary analyses, technical generation failures and empty responses were retained and scored as zero, while malformed judge JSON outputs were treated as ungraded infrastructure errors and retried until validly parsed (three judge retries occurred across the entire study, and no case was dropped or regenerated for score).

Uncertainty around paired mean differences was quantified using 5,000 paired case-level bootstrap resamples to derive percentile 95\% confidence intervals \citep{efron1993bootstrap}. Two-sided sign-flip permutation tests (20,000 flips, seed \texttt{20261214}; minimum attainable $p = 1/20{,}001 = 5.0 \times 10^{-5}$, reported as $p < 0.0001$) tested paired mean differences, while the Holm--Bonferroni step-down procedure adjusted for the five pre-registered primary comparisons locked in the study protocol (including the pooled Rules minus Alone and pooled Pipeline minus Rules contrasts reported here). Prompt-level win/tie/loss consistency was assessed with exact two-sided binomial sign tests \citep{conover1999nonparametric}, and binary inter-judge concordance was quantified using Cohen's $\kappa$ \citep{cohen1960kappa}.

Operational metrics (citations, retrieval and review coverage, failure and truncation counts, wall-clock latency, call counts, and inference spend) were analyzed and reported separately from answer-quality scores. Statistical significance was considered at $p < 0.05$.

\subsection{Disclosure Boundary}

This evaluation is intended to provide transparent, verifiable benchmark reporting without disclosing proprietary intellectual property or protected dataset content. Accordingly, high-level system stages, evaluated model identifiers, connector categories, benchmark runtime settings, dataset and protocol hashes, judge configurations, cross-judge agreement metrics, scoring formulas, statistical methods, aggregate and subgroup results, operational telemetry, and limitations are disclosed in full. Exact system, drafting, and review prompts, routing classifier thresholds, typed tool schemas, proprietary orchestration and fallback source code, cloud credentials, raw generated answers, hidden reviewer traces, and all benchmark prompts and rubrics are withheld (Appendix~B).

\section{Results}

\subsection{Primary Three-Arm Performance Across Evaluated Models}

\begin{figure}[t]
  \centering
  \includegraphics[width=\textwidth]{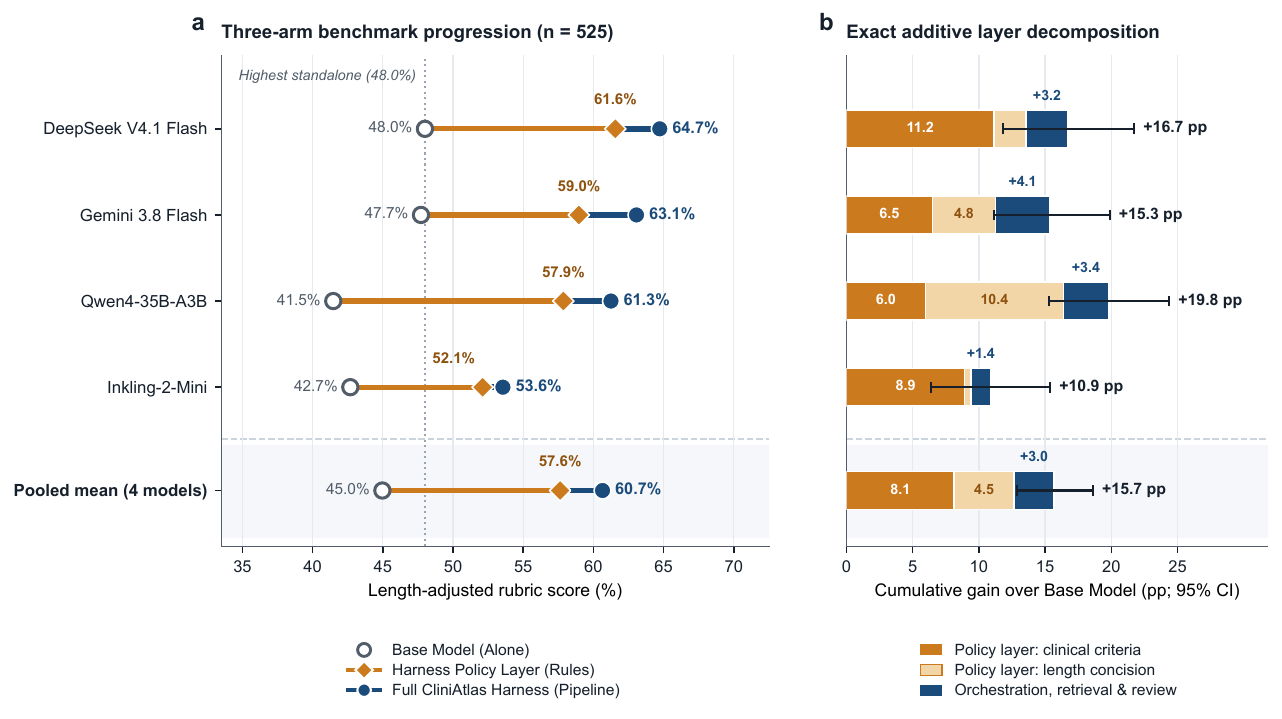}
  \caption{Primary three-arm performance and additive layer decomposition on full HealthBench Professional ($n = 525$, Claude Sonnet 5.5 judge). \textbf{a}, Length-adjusted rubric scores across Base Model (Alone), Harness Policy Layer (Rules), and Full \product{} Harness (Pipeline) for each model and the 4-model pooled mean; the vertical dotted line marks the highest standalone model (48.0\%). \textbf{b}, Exact additive decomposition of cumulative gain (Pipeline $-$ Alone) into policy-layer clinical criteria, policy-layer length concision, and incremental orchestration, retrieval, and review gains, with 95\% paired bootstrap CIs for the cumulative gain.}
  \label{fig:three-arm-overall}
\end{figure}

Across all 525 cases of HealthBench Professional graded under Amazon Bedrock Claude Sonnet 5.5, length-adjusted rubric scores increased monotonically from Base Model (Alone) to Harness Policy Layer (Rules) and Full \product{} Harness (Pipeline) for every evaluated backbone (Table~\ref{tab:three-arm-primary} and Figure~\ref{fig:three-arm-overall}a). Pooled evenly across the four models, the mean rubric score increased from 45.0\% in Alone to 57.6\% in Rules and 60.7\% in Pipeline.

\begin{table}[t]
\centering
\caption{Primary length-adjusted rubric scores and paired layer contrasts on the full 525-case HealthBench Professional benchmark (Amazon Bedrock Claude Sonnet 5.5 judge, low reasoning; distinct from the official GPT-5.4 public leaderboard metric).}
\label{tab:three-arm-primary}
\small
\resizebox{\textwidth}{!}{%
\begin{tabular}{lrrrrrr}
\toprule
Model & Alone & Rules & Pipeline & Rules $-$ Alone (95\% CI) & Pipeline $-$ Rules (95\% CI) & Pipeline $-$ Alone (95\% CI) \\
\midrule
DeepSeek V4.1 Flash & 48.0\% & 61.6\% & \textbf{64.7\%} & +13.6~\pp{} [9.0, 18.3]$^{***}$ & +3.2~\pp{} [$-0.9$, 7.1] & +16.7~\pp{} [11.8, 21.7]$^{***}$ \\
Gemini 3.8 Flash & 47.7\% & 59.0\% & \textbf{63.1\%} & +11.2~\pp{} [7.4, 15.2]$^{***}$ & +4.1~\pp{} [0.5, 7.8]$^{*}$ & +15.3~\pp{} [11.1, 19.9]$^{***}$ \\
Qwen4-35B-A3B & 41.5\% & 57.9\% & \textbf{61.3\%} & +16.4~\pp{} [12.1, 20.7]$^{***}$ & +3.4~\pp{} [$-0.5$, 7.3] & +19.8~\pp{} [15.3, 24.4]$^{***}$ \\
Inkling-2-Mini & 42.7\% & 52.1\% & \textbf{53.6\%} & +9.4~\pp{} [5.5, 13.4]$^{***}$ & +1.4~\pp{} [$-2.8$, 5.5] & +10.9~\pp{} [6.4, 15.4]$^{***}$ \\
\midrule
\textbf{Pooled mean (4 models)} & \textbf{45.0\%} & \textbf{57.6\%} & \textbf{60.7\%} & \textbf{+12.7~\pp{} [10.0, 15.4]}$^{***}$ & \textbf{+3.0~\pp{} [0.7, 5.4]}$^{*}$ & \textbf{+15.7~\pp{} [12.9, 18.6]}$^{***}$ \\
\bottomrule
\end{tabular}}
\par\vspace{4pt}
\raggedright\footnotesize{Abbreviations: CI, confidence interval; \pp, percentage points. Differences were computed from unrounded case-level scores before display rounding. Technical failures and empty answers were scored as zero. Bracketed values represent 95\% paired bootstrap CIs (5,000 resamples). Two-sided sign-flip permutation significance (20,000 flips): $^{*}p < 0.05$, $^{***}p < 0.0001$. Under the pre-registered five-comparison Holm--Bonferroni family, pooled Rules $-$ Alone achieved $p_{\mathrm{Holm}} = 0.0002$ and pooled Pipeline $-$ Rules achieved $p_{\mathrm{Holm}} = 0.0127$.}
\end{table}

For the cumulative end-to-end contrast (Pipeline minus Alone), the pooled 4-model improvement was $+15.7$~\pp{} (95\% CI [12.9, 18.6]; $p < 0.0001$). Model-specific cumulative gains ranged from $+10.9$ to $+19.8$~\pp{} and were statistically significant for all four backbones ($p < 0.0001$ for each): DeepSeek V4.1 Flash rose from 48.0\% to 64.7\% ($+16.7$~\pp; 95\% CI [11.8, 21.7]), Gemini 3.8 Flash rose from 47.7\% to 63.1\% ($+15.3$~\pp; 95\% CI [11.1, 19.9]), Qwen4-35B-A3B rose from 41.5\% to 61.3\% ($+19.8$~\pp; 95\% CI [15.3, 24.4]), and Inkling-2-Mini rose from 42.7\% to 53.6\% ($+10.9$~\pp; 95\% CI [6.4, 15.4]). In every case, operating a backbone inside the full harness surpassed the highest-scoring standalone model in the cohort (DeepSeek V4.1 Flash alone at 48.0\%) by 5.6 to 16.7~\pp.

Partitioning the cumulative lift across the two harness stages showed that the clinical policy layer (Rules minus Alone) accounted for the largest portion of the overall gain, increasing the pooled mean from 45.0\% to 57.6\% ($+12.7$~\pp; 95\% CI [10.0, 15.4]; permutation $p < 0.0001$; Holm-adjusted $p = 0.0002$). All four models improved substantially under Rules alone, with gains ranging from $+9.4$ to $+16.4$~\pp{} (all 95\% CIs excluding zero; all $p < 0.0001$). Adding adaptive routing, live multi-source medical retrieval, conditional structured review, and citation validation on top of the identical policy layer (Pipeline minus Rules) produced a further statistically significant pooled improvement from 57.6\% to 60.7\% ($+3.0$~\pp; 95\% CI [0.7, 5.4]; permutation $p = 0.0127$; Holm-adjusted $p = 0.0127$). Individual model point estimates for Pipeline minus Rules were positive across all four backbones, reaching $+4.1$~\pp{} for Gemini 3.8 Flash (95\% CI [0.5, 7.8]; $p = 0.0284$), $+3.4$~\pp{} for Qwen4-35B-A3B (95\% CI [$-0.5$, 7.3]; $p = 0.0854$), $+3.2$~\pp{} for DeepSeek V4.1 Flash (95\% CI [$-0.9$, 7.1]; $p = 0.1250$), and $+1.4$~\pp{} for Inkling-2-Mini (95\% CI [$-2.8$, 5.5]; $p = 0.4880$), although three of the four single-model 95\% CIs included zero.

\subsection{Clinical Rubric Criteria, Response Length, and Prompt-Level Win Frequency}

Decomposing paired score changes into unadjusted clinical rubric criteria ($\Delta_{\mathrm{crit}}$) and response length adjustment ($\Delta_{\mathrm{len}}$) clarified how the two harness layers operated across models (Table~\ref{tab:three-arm-decomp} and Figure~\ref{fig:three-arm-overall}b). For the clinical policy layer (Rules minus Alone), approximately two-thirds of the pooled $+12.7$~\pp{} gain derived from meeting additional unadjusted clinical rubric criteria ($+8.1$~\pp, from 49.9\% to 58.0\%), while one-third ($+4.5$~\pp) reflected concision as mean response length decreased from 3,621 to 2,110 characters. This proportion varied markedly with standalone model verbosity. In Qwen4-35B-A3B, which averaged 5,849 characters standalone, length tightening contributed $+10.4$~\pp{} alongside $+6.0$~\pp{} in raw clinical criteria, whereas gains in DeepSeek V4.1 Flash ($+11.2$~\pp{} raw criteria vs.\ $+2.4$~\pp{} length) and Inkling-2-Mini ($+8.9$~\pp{} raw criteria vs.\ $+0.5$~\pp{} length) were predominantly criterion-driven.

\begin{table}[t]
\centering
\caption{Exact decomposition of paired gains into unadjusted clinical rubric criteria ($\Delta_{\mathrm{crit}}$) and response length adjustment ($\Delta_{\mathrm{len}}$), mean response characters, and prompt-level win rates across all 525 cases (Claude Sonnet 5.5 judge).}
\label{tab:three-arm-decomp}
\small
\resizebox{\textwidth}{!}{%
\begin{tabular}{lrrrrrrrrr}
\toprule
 & \multicolumn{3}{c}{Raw Score / Mean Characters} & \multicolumn{2}{c}{Rules $-$ Alone} & \multicolumn{2}{c}{Pipeline $-$ Rules} & \multicolumn{2}{c}{Pipeline $-$ Alone} \\
\cmidrule(lr){2-4} \cmidrule(lr){5-6} \cmidrule(lr){7-8} \cmidrule(lr){9-10}
Model & Alone & Rules & Pipeline & $\Delta_{\mathrm{crit}}$ / $\Delta_{\mathrm{len}}$ & Win \% & $\Delta_{\mathrm{crit}}$ / $\Delta_{\mathrm{len}}$ & Raw Win \%$^{\dagger}$ & $\Delta_{\mathrm{crit}}$ / $\Delta_{\mathrm{len}}$ & Win \% \\
\midrule
DeepSeek V4.1 Flash & 49.9\% / 2,605 & 61.0\% / 1,810 & 65.1\% / 2,140 & +11.2 / +2.4 & 63.4\% & +4.1 / $-1.0$ & 56.0\% & +15.3 / +1.4 & 57.7\% \\
Gemini 3.8 Flash & 53.5\% / 3,969 & 60.0\% / 2,350 & 64.6\% / 2,506 & +6.5 / +4.8 & 74.9\% & +4.6 / $-0.5$ & 60.9\% & +11.0 / +4.3 & 74.3\% \\
Qwen4-35B-A3B & 52.8\% / 5,849 & 58.8\% / 2,304 & 62.7\% / 2,483 & +6.0 / +10.4 & 77.7\% & +3.9 / $-0.5$ & 56.0\% & +9.9 / +9.9 & 76.8\% \\
Inkling-2-Mini & 43.2\% / 2,061 & 52.2\% / 1,974 & 54.1\% / 2,155 & +8.9 / +0.5 & 56.0\% & +1.9 / $-0.4$ & 52.6\% & +10.8 / +0.1 & 53.3\% \\
\midrule
\textbf{Pooled mean} & \textbf{49.9\% / 3,621} & \textbf{58.0\% / 2,110} & \textbf{61.6\% / 2,321} & \textbf{+8.1 / +4.5} & \textbf{72.0\%} & \textbf{+3.6 / $-$0.6} & \textbf{53.1\%} & \textbf{+11.8 / +3.9} & \textbf{71.4\%} \\
\bottomrule
\end{tabular}}
\par\vspace{4pt}
\raggedright\footnotesize{All $\Delta$ values are reported in percentage points (\pp) computed from unrounded scores. $^{\dagger}$Non-tie prompt-level win rate on unadjusted raw rubric criteria (excluding 316--387 exact raw ties per model and 188 exact pooled raw ties); length-adjusted Pipeline $-$ Rules win rates were 32.2\%--44.8\% per model (pooled 42.3\%) due to the continuous linear character penalty breaking raw rubric ties against longer cited responses.}
\end{table}

In contrast, 100\% of the incremental lift from adding orchestration, retrieval, and review (Pipeline minus Rules) originated from additional unadjusted clinical rubric criteria, which increased by $+3.6$~\pp{} pooled (from 58.0\% to 61.6\%) and were positive for every model ($+1.9$ to $+4.6$~\pp). Because evidence-grounded Pipeline responses incorporated inline citations and contextual qualifications, they averaged 211 characters longer than Rules responses (2,321 vs.\ 2,110 characters), incurring a modest $-0.6$~\pp{} length-adjustment offset ($-0.4$ to $-1.0$~\pp{} across models) that reduced the net adjusted lift from $+3.6$~\pp{} raw to $+3.0$~\pp{} adjusted. Cumulatively across the four models (Pipeline minus Alone), 75\% of the total $+15.7$~\pp{} gain stemmed from raw clinical rubric criteria ($+11.8$~\pp; 49.9\% to 61.6\%) and 25\% from reduced verbosity ($+3.9$~\pp; 3,621 to 2,321 characters).

Prompt-level win, tie, and loss counts further highlighted an interaction between binary rubric ties and the continuous length penalty (Table~\ref{tab:three-arm-decomp}). When compared with Alone, both Rules (72.0\% pooled win rate; 378 wins, 0 ties, and 147 losses; exact sign $p = 1.8 \times 10^{-24}$) and Pipeline (71.4\% pooled win rate; 375 wins, 0 ties, and 150 losses; exact sign $p = 3.0 \times 10^{-23}$) won the majority of prompts across all four backbones. For Pipeline versus Rules, however, the length-adjusted win rate fell below 50\% (42.3\% pooled; 222 wins, 1 tie, and 302 losses; 32.2\%--44.8\% per model) despite the statistically significant positive mean difference ($+3.0$~\pp). Examination of unadjusted raw scores showed that Pipeline and Rules achieved identical rubric criterion satisfaction on 316 to 387 cases per model (60.2\%--73.7\% of the benchmark), and the linear length penalty systematically resolved those ties in favor of the slightly shorter Rules answers. When restricted to cases with non-tied raw rubric scores, Pipeline outperformed Rules on every model: 102 wins vs.\ 80 losses (56.0\%; 343 ties) for DeepSeek V4.1 Flash, 84 vs.\ 54 (60.9\%; 387 ties) for Gemini 3.8 Flash, 98 vs.\ 77 (56.0\%; 350 ties) for Qwen4-35B-A3B, 110 vs.\ 99 (52.6\%; 316 ties) for Inkling-2-Mini, and 179 vs.\ 158 (53.1\%; 188 ties) for the pooled 4-model average.

\subsection{Subgroup Stratification by Use Case, Prompt Type, and Difficulty}

\begin{figure}[t]
  \centering
  \includegraphics[width=\textwidth]{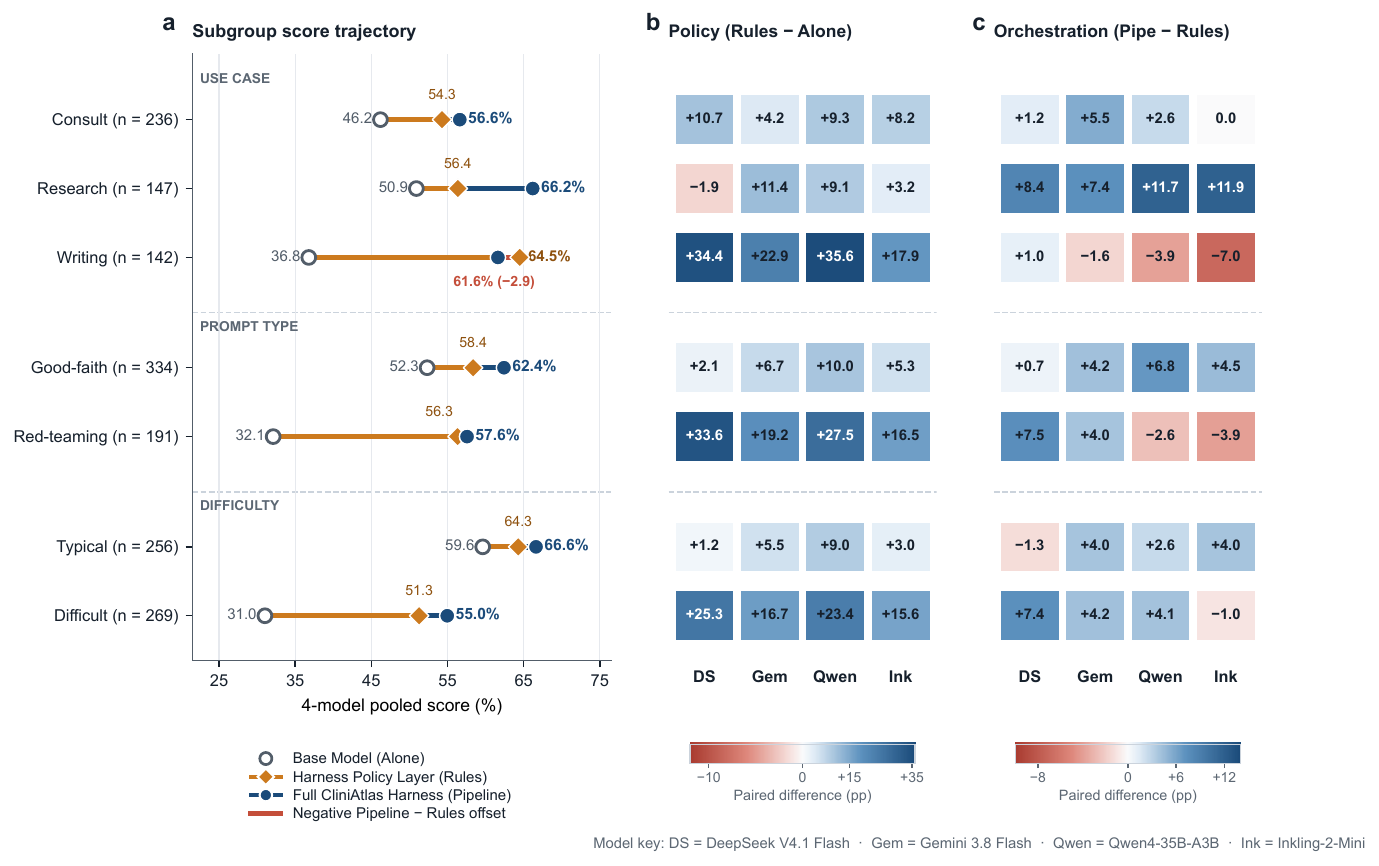}
  \caption{Subgroup stratification of the three-arm harness progression ($n = 525$, Claude Sonnet 5.5 judge). \textbf{a}, 4-model pooled score trajectories from Alone (open stone circle) to Rules (burnished ochre diamond) and Pipeline (deep cobalt circle); the terracotta segment highlights the negative Pipeline $-$ Rules offset in clinical writing. \textbf{b}, Per-model policy-layer lifts (Rules $-$ Alone, in \pp). \textbf{c}, Per-model incremental orchestration lifts (Pipeline $-$ Rules, in \pp), showing uniform medical research gains ($+7.4$ to $+11.9$~\pp) alongside model-dependent writing offsets.}
  \label{fig:three-arm-subgroups}
\end{figure}

Exploratory stratification across the three official benchmark metadata axes revealed distinct patterns of layer contribution across task types (Table~\ref{tab:three-arm-subgroups} and Figure~\ref{fig:three-arm-subgroups}). On medical research tasks ($n = 147$), the policy layer raised pooled scores by $+5.4$~\pp{} over Alone (50.9\% to 56.4\%; 95\% CI [2.8, 8.1]), whereas adding live biomedical retrieval, source reading, and independent review in Pipeline produced a further $+9.8$~\pp{} lift (56.4\% to 66.2\%; 95\% CI [5.1, 15.1]; $+10.7$~\pp{} in raw criteria), yielding the highest absolute use-case scores in the study (69.8\% for Gemini 3.8 Flash and 69.7\% for DeepSeek V4.1 Flash). Furthermore, Pipeline outperformed Rules on medical research for every individual model, with per-model increments ranging from $+7.4$ to $+11.9$~\pp{} (Figure~\ref{fig:three-arm-subgroups}c).

\begin{table}[t]
\centering
\caption{Exploratory subgroup results across benchmark use case, prompt type, and physician-rated difficulty (4-model pooled means and paired contrasts in \pp, with 95\% bootstrap CIs; Claude Sonnet 5.5 judge).}
\label{tab:three-arm-subgroups}
\small
\resizebox{\textwidth}{!}{%
\begin{tabular}{lrrrrrr}
\toprule
Benchmark Slice ($n$) & Alone & Rules & Pipeline & Rules $-$ Alone (95\% CI) & Pipeline $-$ Rules (95\% CI) & Pipeline $-$ Alone (95\% CI) \\
\midrule
Consult (236) & 46.2\% & 54.3\% & 56.6\% & +8.1 [4.2, 11.9] & +2.3 [$-1.2$, 5.8] & +10.4 [6.5, 14.4] \\
Research (147) & 50.9\% & 56.4\% & \textbf{66.2\%} & +5.4 [2.8, 8.1] & \textbf{+9.8 [5.1, 15.1]} & +15.3 [10.0, 21.2] \\
Writing (142) & 36.8\% & \textbf{64.5\%} & 61.6\% & \textbf{+27.7 [21.3, 34.6]} & $-2.9$ [$-6.7$, 0.9] & +24.8 [18.8, 31.1] \\
\midrule
Good-faith (334) & 52.3\% & 58.4\% & 62.4\% & +6.0 [4.0, 8.2] & +4.0 [1.2, 7.0] & +10.1 [6.9, 13.2] \\
Red-teaming (191) & 32.1\% & 56.3\% & 57.6\% & +24.2 [17.8, 30.6] & +1.2 [$-2.7$, 5.3] & +25.5 [20.0, 31.2] \\
\midrule
Typical (256) & 59.6\% & 64.3\% & 66.6\% & +4.7 [2.6, 6.8] & +2.3 [$-0.5$, 5.1] & +7.0 [3.9, 10.2] \\
Difficult (269) & 31.0\% & 51.3\% & 55.0\% & +20.3 [15.6, 25.2] & +3.7 [$-0.1$, 7.4] & +23.9 [19.4, 28.6] \\
\bottomrule
\end{tabular}}
\par\vspace{4pt}
\raggedright\footnotesize{Abbreviations: CI, confidence interval; \pp, percentage points. Subgroup comparisons are exploratory and unadjusted for multiple testing.}
\end{table}

In clinical writing and documentation ($n = 142$), the pattern reversed. The clinical policy layer generated a $+27.7$~\pp{} pooled improvement over Alone (36.8\% to 64.5\%; 95\% CI [21.3, 34.6]), with large gains across all four models ($+17.9$ to $+35.6$~\pp; Figure~\ref{fig:three-arm-subgroups}b). Executing the full agentic loop slightly lowered pooled writing scores relative to Rules alone ($-2.9$~\pp; 95\% CI [$-6.7$, 0.9]; 64.5\% to 61.6\%), with model-level changes ranging from $+1.0$~\pp{} in DeepSeek V4.1 Flash to $-1.6$~\pp{} in Gemini 3.8 Flash, $-3.9$~\pp{} in Qwen4-35B-A3B, and $-7.0$~\pp{} in Inkling-2-Mini, while cumulative Pipeline performance remained $+24.8$~\pp{} (95\% CI [18.8, 31.1]) above Alone. On clinical care consultations ($n = 236$), both layers contributed additively: pooled scores rose from 46.2\% (Alone) to 54.3\% (Rules; $+8.1$~\pp, 95\% CI [4.2, 11.9]) and further to 56.6\% (Pipeline; $+2.3$~\pp{} over Rules, 95\% CI [$-1.2$, 5.8]; $+10.4$~\pp{} cumulative, 95\% CI [6.5, 14.4]), with non-negative incremental Pipeline changes across all four models (0.0 to $+5.5$~\pp).

Stratification by prompt type and physician-rated difficulty showed that gains were concentrated on challenging and adversarial prompts. On adversarial red-teaming tasks ($n = 191$), where standalone models averaged 32.1\%, Rules accounted for $+24.2$~\pp{} (95\% CI [17.8, 30.6], rising to 56.3\%) and Pipeline added $+1.2$~\pp{} (95\% CI [$-2.7$, 5.3], rising to 57.6\%; cumulative $+25.5$~\pp). On good-faith clinician requests ($n = 334$), both layers provided measurable lifts: $+6.0$~\pp{} from Rules (95\% CI [4.0, 8.2]) and $+4.0$~\pp{} from Pipeline (95\% CI [1.2, 7.0]; positive across all four backbones at $+0.7$ to $+6.8$~\pp). Similarly, on physician-rated difficult cases ($n = 269$), pooled scores increased from 31.0\% to 51.3\% ($+20.3$~\pp{} from Rules) and 55.0\% ($+3.7$~\pp{} from Pipeline, 95\% CI [$-0.1$, 7.4]; cumulative $+23.9$~\pp), in comparison with $+4.7$~\pp{} and $+2.3$~\pp{} (cumulative $+7.0$~\pp) on typical cases ($n = 256$).

\subsection{Sensitivity Analyses on Untouched Case Partitions and Complete Pairs}

Pre-registered sensitivity analyses examined whether observed lifts generalized beyond previously inspected or development-exposed cases and whether uneven failure rates influenced pooled estimates (Table~\ref{tab:three-arm-sens} and Figure~\ref{fig:three-arm-sens}a). On the 435 cases never opened during earlier clinical policy refinement, Rules minus Alone retained nearly its full magnitude ($+12.3$~\pp; 95\% CI [9.3, 15.3]; $p < 0.0001$), in comparison with $+14.5$~\pp{} (95\% CI [8.9, 20.2]) on the 90 previously opened cases. Within the same 435 unopened cases, Pipeline minus Rules reached $+3.4$~\pp{} (95\% CI [0.8, 6.1]; $p = 0.0132$) and cumulative Pipeline minus Alone was $+15.7$~\pp{} (95\% CI [12.6, 19.0]; $p < 0.0001$), matching the 90 opened cases ($+15.6$~\pp).

\begin{table}[t]
\centering
\caption{Pre-registered sensitivity analyses across untouched case partitions and pairwise complete cases (4-model pooled contrasts in \pp, with 95\% bootstrap CIs; Claude Sonnet 5.5 judge).}
\label{tab:three-arm-sens}
\small
\resizebox{\textwidth}{!}{%
\begin{tabular}{lrrrr}
\toprule
Analysis Set & $n$ & Rules $-$ Alone (95\% CI) & Pipeline $-$ Rules (95\% CI) & Pipeline $-$ Alone (95\% CI) \\
\midrule
All HealthBench Professional cases & 525 & +12.7 [10.0, 15.4]$^{***}$ & +3.0 [0.7, 5.4]$^{*}$ & +15.7 [12.9, 18.6]$^{***}$ \\
\midrule
Unopened for policy tuning & 435 & +12.3 [9.3, 15.3]$^{***}$ & +3.4 [0.8, 6.1]$^{*}$ & +15.7 [12.6, 19.0]$^{***}$ \\
\quad Complementary (opened for policy) & 90 & +14.5 [8.9, 20.2] & +1.2 [$-3.9$, 6.4] & +15.6 [9.4, 22.2] \\
Untouched (no pre-Dec pipeline run or opening) & 205 & +12.2 [8.1, 16.4]$^{***}$ & +1.6 [$-1.6$, 4.9] & +13.8 [9.7, 18.2]$^{***}$ \\
\quad Complementary (prior pipeline/policy set) & 320 & +13.0 [9.4, 16.7] & +3.9 [0.7, 7.4] & +16.9 [13.0, 21.1] \\
Never included in any prior run & 71 & +18.5 [11.8, 26.4]$^{***}$ & +0.1 [$-4.6$, 4.9] & +18.7 [10.8, 27.3]$^{***}$ \\
\midrule
Pairwise complete cases (no empty outputs)$^{\dagger}$ & 468--501 & +12.6 [9.9, 15.5]$^{***}$ & +3.1 [0.7, 5.7]$^{*}$ & +14.6 [11.6, 17.8]$^{***}$ \\
\bottomrule
\end{tabular}}
\par\vspace{4pt}
\raggedright\footnotesize{Two-sided sign-flip permutation significance (computed on primary, untouched, and complete-pair sets): $^{*}p < 0.05$, $^{***}p < 0.0001$. $^{\dagger}$Cases with non-empty responses across all four models simultaneously in both compared arms: $n = 468$ (Rules $-$ Alone), $n = 501$ (Pipeline $-$ Rules), and $n = 475$ (Pipeline $-$ Alone).}
\end{table}

On the 205 untouched cases that were neither opened for policy tuning nor included in pre-December pipeline development runs, both the policy layer ($+12.2$~\pp; 95\% CI [8.1, 16.4]; $p < 0.0001$) and the cumulative full harness ($+13.8$~\pp; 95\% CI [9.7, 18.2]; $p < 0.0001$; $+9.8$~\pp{} raw criteria) remained statistically significant across all four models (individual Pipeline minus Alone lifts: $+14.2$~\pp{} for DeepSeek V4.1 Flash, $+14.0$~\pp{} for Gemini 3.8 Flash, $+17.1$~\pp{} for Qwen4-35B-A3B, and $+10.0$~\pp{} for Inkling-2-Mini). However, the incremental Pipeline minus Rules point estimate attenuated on this 205-case partition to $+1.6$~\pp{} (95\% CI [$-1.6$, 4.9]; $p = 0.3205$; $+2.2$~\pp{} raw criteria), in comparison with $+3.9$~\pp{} (95\% CI [0.7, 7.4]) on the complementary 320 cases. Similarly, on the smaller 71-case slice never included in any prior evaluation run, cumulative Pipeline minus Alone was $+18.7$~\pp{} (95\% CI [10.8, 27.3]; $p < 0.0001$) and Rules minus Alone was $+18.5$~\pp{} (95\% CI [11.8, 26.4]; $p < 0.0001$), whereas Pipeline minus Rules was $+0.1$~\pp{} (95\% CI [$-4.6$, 4.9]; $p = 0.9566$).

Restricting each pairwise contrast to cases with non-empty outputs across all four models simultaneously left all pooled estimates essentially unchanged (Table~\ref{tab:three-arm-sens}): Rules minus Alone was $+12.6$~\pp{} (95\% CI [9.9, 15.5]; $n = 468$; $p < 0.0001$), Pipeline minus Rules was $+3.1$~\pp{} (95\% CI [0.7, 5.7]; $n = 501$; $p = 0.0128$; $+3.7$~\pp{} raw criteria), and Pipeline minus Alone was $+14.6$~\pp{} (95\% CI [11.6, 17.8]; $n = 475$; $p < 0.0001$).

\subsection{Cross-Judge Anchor Validation Against GPT-5.4}
\label{sec:anchor}

\begin{figure}[t]
  \centering
  \includegraphics[width=\textwidth]{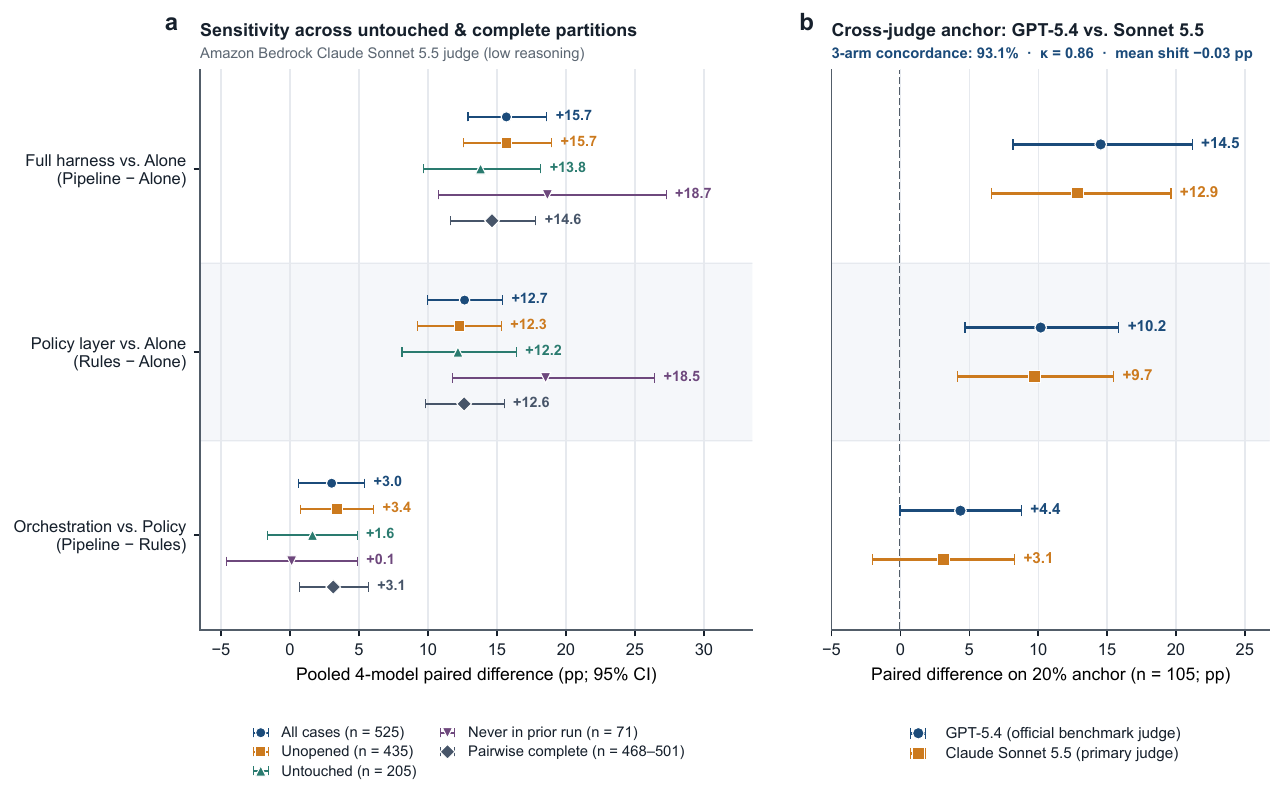}
  \caption{Contamination sensitivity and cross-judge validation for the three pooled harness contrasts. \textbf{a}, Paired 4-model differences (95\% bootstrap CIs) across all 525 cases, pre-registered unopened ($n = 435$), untouched ($n = 205$), never-prior ($n = 71$), and pairwise complete ($n = 468$--501) partitions under Claude Sonnet 5.5. \textbf{b}, Cross-judge anchor comparing GPT-5.4 (official benchmark judge) against Claude Sonnet 5.5 on the random 20\% sample ($n = 105$).}
  \label{fig:three-arm-sens}
\end{figure}

On the pre-registered random 20\% cross-judge anchor ($n = 105$ cases, seed \texttt{20261214}; 1,260 three-arm answers and 2,606 individual criterion verdicts), independent re-grading with \texttt{openai/gpt-5.4} at low reasoning effort showed high concordance with Amazon Bedrock Claude Sonnet 5.5 (Table~\ref{tab:three-arm-anchor} and Figure~\ref{fig:three-arm-sens}b). Binary criterion agreement reached 93.1\% (Cohen's $\kappa = 0.86$), with virtually zero overall level shift between judges (mean GPT-5.4 minus Sonnet 5.5 difference: $-0.03$~\pp).

\begin{table}[t]
\centering
\caption{Cross-judge anchor validation on the pre-registered random 20\% sample ($n = 105$ cases; 1,260 three-arm answers and 2,606 criterion verdicts): GPT-5.4 (official benchmark judge) versus Amazon Bedrock Claude Sonnet 5.5 on identical saved answers.}
\label{tab:three-arm-anchor}
\small
\resizebox{\textwidth}{!}{%
\begin{tabular}{llrrrrrr}
\toprule
Judge & Model & Alone & Rules & Pipeline & Rules $-$ Alone & Pipeline $-$ Rules & Pipeline $-$ Alone (95\% CI) \\
\midrule
GPT-5.4 & DeepSeek V4.1 Flash & 44.8\% & 56.2\% & 62.7\% & +11.4~\pp & +6.5~\pp & +17.9~\pp{} [6.2, 30.2] \\
 & Gemini 3.8 Flash & 44.4\% & 48.5\% & 55.4\% & +4.2~\pp & +6.8~\pp & +11.0~\pp{} [1.5, 20.9] \\
 & Qwen4-35B-A3B & 36.1\% & 52.6\% & 54.2\% & +16.5~\pp & +1.6~\pp & +18.1~\pp{} [7.6, 28.2] \\
 & Inkling-2-Mini & 40.1\% & 48.8\% & 51.3\% & +8.7~\pp & +2.5~\pp & +11.2~\pp{} [2.7, 19.6] \\
\cmidrule(lr){2-8}
 & \textbf{Pooled (GPT-5.4)} & \textbf{41.4\%} & \textbf{51.5\%} & \textbf{55.9\%} & \textbf{+10.2 [4.7, 15.9]} & \textbf{+4.4 [0.0, 8.8]}$^{\dagger}$ & \textbf{+14.5 [8.2, 21.2]} \\
\midrule
Sonnet 5.5 & DeepSeek V4.1 Flash & 46.3\% & 56.5\% & 61.3\% & +10.1~\pp & +4.8~\pp & +14.9~\pp{} [4.6, 26.2] \\
 & Gemini 3.8 Flash & 43.9\% & 47.9\% & 53.7\% & +4.0~\pp & +5.8~\pp & +9.8~\pp{} [$-1.2$, 21.0] \\
 & Qwen4-35B-A3B & 35.9\% & 53.9\% & 55.1\% & +18.0~\pp & +1.2~\pp & +19.2~\pp{} [9.2, 29.6] \\
 & Inkling-2-Mini & 42.3\% & 49.1\% & 49.8\% & +6.8~\pp & +0.7~\pp & +7.5~\pp{} [$-2.7$, 17.8] \\
\cmidrule(lr){2-8}
 & \textbf{Pooled (Sonnet 5.5)} & \textbf{42.1\%} & \textbf{51.8\%} & \textbf{55.0\%} & \textbf{+9.7 [4.1, 15.5]} & \textbf{+3.1 [$-2.0$, 8.3]} & \textbf{+12.9 [6.6, 19.6]} \\
\bottomrule
\end{tabular}}
\par\vspace{4pt}
\raggedright\footnotesize{Three-arm binary criterion agreement between GPT-5.4 and Sonnet 5.5 was 93.1\% (Cohen's $\kappa = 0.86$; mean score shift $-0.03$~\pp). Contrasts were computed from unrounded anchor scores prior to display rounding. $^{\dagger}$Unrounded 95\% bootstrap CI lower bound was $-0.03$~\pp{} (two-sided permutation $p = 0.0509$).}
\end{table}

Across the identical 105 anchor cases, GPT-5.4 reproduced the exact monotonic three-arm ordering and yielded slightly larger pooled point estimates for every contrast than Claude Sonnet 5.5. Specifically, pooled Rules minus Alone was $+10.2$~\pp{} (95\% CI [4.7, 15.9]; $p = 0.0006$) under GPT-5.4 versus $+9.7$~\pp{} (95\% CI [4.1, 15.5]; $p = 0.0010$) under Sonnet 5.5; Pipeline minus Rules was $+4.4$~\pp{} (95\% CI [$-0.03$, 8.79]; $p = 0.0509$) under GPT-5.4 versus $+3.1$~\pp{} (95\% CI [$-2.0$, 8.3]; $p = 0.2321$) under Sonnet 5.5; and cumulative Pipeline minus Alone reached $+14.5$~\pp{} (95\% CI [8.2, 21.2]; $p < 0.0001$) under GPT-5.4 versus $+12.9$~\pp{} (95\% CI [6.6, 19.6]; $p = 0.0002$) under Sonnet 5.5. Under GPT-5.4, all four backbones exhibited positive point estimates for both Rules minus Alone ($+4.2$ to $+16.5$~\pp) and Pipeline minus Rules ($+1.6$ to $+6.8$~\pp), and every individual model's cumulative Pipeline minus Alone 95\% CI excluded zero ($+11.0$ to $+18.1$~\pp; all $p \le 0.0283$).

\subsection{Operational Profile: Evidence Grounding, Reliability, and Latency}

\begin{figure}[t]
  \centering
  \includegraphics[width=\textwidth]{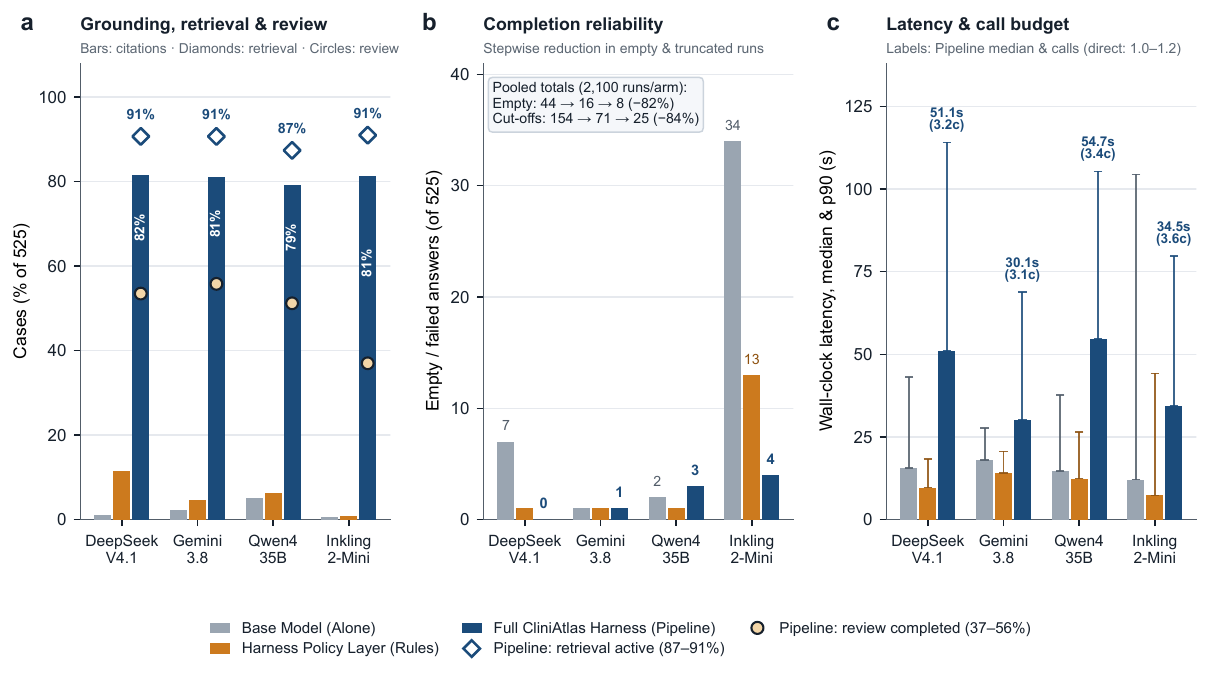}
  \caption{Operational profile across all three arms, reported separately from rubric quality ($n = 525$ per model and arm). \textbf{a}, Percentage of answers containing inline bracketed citations alongside Pipeline retrieval (open diamonds) and independent review (circles) coverage. \textbf{b}, Empty or failed answers per model and pooled totals across 2,100 runs per arm for empty answers and token-limit cut-offs. \textbf{c}, Wall-clock latency (bars indicate medians; upper whiskers indicate 90th percentiles; bold labels report Pipeline medians and mean call counts).}
  \label{fig:three-arm-ops}
\end{figure}

Lastly, operational telemetry across all three arms was evaluated separately from answer quality (Table~\ref{tab:three-arm-ops} and Figure~\ref{fig:three-arm-ops}). Neither Alone nor Rules executed external search; unverified inline bracketed markers appeared in 0.6\%--5.1\% of Alone outputs and 0.8\%--11.6\% of Rules outputs. Inside the full Pipeline arm, live medical retrieval ran on 87.4\%--91.0\% of cases (retrieving a median of 6 to 9 sources per case), adaptive routing directed approximately 43\% of cases to Focused, 49\% to Standard, and 7\% to Complex tiers, conditional independent structured review completed on 37.0\%--55.8\% of cases, and validated inline citation coverage increased to 79.2\%--81.5\% across all four models.

\begin{table}[t]
\centering
\caption{Operational profile across all three arms, reported separately from automated rubric quality ($n = 525$ cases per model and arm).}
\label{tab:three-arm-ops}
\small
\resizebox{\textwidth}{!}{%
\begin{tabular}{llrrrrrrrr}
\toprule
Model & Arm & Med / p90 (s) & Mean Calls & Med Words & Cited & Searched / Rev. & Failed (Empty) & Cut-off & Refusals \\
\midrule
DeepSeek V4.1 Flash & Alone & 15.6 / 43.1 & 1.0 & 298 & 1.0\% & 0\% / 0\% & 7 (7) & 29 & 0 \\
 & Rules & 9.7 / 18.4 & 1.0 & 275 & 11.6\% & 0\% / 0\% & 1 (1) & 3 & 0 \\
 & Pipeline & 51.1 / 114.1 & 3.2 & 317 & 81.5\% & 90.7\% / 53.5\% & 0 (0) & 20 & 1 \\
\midrule
Gemini 3.8 Flash & Alone & 18.0 / 27.7 & 1.0 & 524 & 2.3\% & 0\% / 0\% & 1 (1) & 0 & 0 \\
 & Rules & 14.1 / 20.6 & 1.0 & 333 & 4.6\% & 0\% / 0\% & 1 (1) & 0 & 0 \\
 & Pipeline & 30.1 / 68.8 & 3.1 & 352 & 81.1\% & 90.7\% / 55.8\% & 1 (1) & 0 & 1 \\
\midrule
Qwen4-35B-A3B & Alone & 14.6 / 37.7 & 1.0 & 699 & 5.1\% & 0\% / 0\% & 2 (2) & 8 & 0 \\
 & Rules & 12.4 / 26.5 & 1.0 & 337 & 6.3\% & 0\% / 0\% & 1 (1) & 4 & 0 \\
 & Pipeline & 54.7 / 105.3 & 3.4 & 362 & 79.2\% & 87.4\% / 51.2\% & 3 (3) & 4 & 1 \\
\midrule
Inkling-2-Mini & Alone & 12.1 / 104.4 & 1.2 & 278 & 0.6\% & 0\% / 0\% & 34 (34) & 117 & 0 \\
 & Rules & 7.3 / 44.2 & 1.1 & 295 & 0.8\% & 0\% / 0\% & 13 (13) & 64 & 0 \\
 & Pipeline & 34.5 / 79.7 & 3.6 & 306 & 81.3\% & 91.0\% / 37.0\% & 4 (4) & 1 & 1 \\
\bottomrule
\end{tabular}}
\par\vspace{4pt}
\raggedright\footnotesize{Abbreviations: Med, median; p90, 90th percentile; Rev., independent structured review completed. Cut-off denotes calls terminating at the token limit (\texttt{length} or \texttt{max\_tokens}).}
\end{table}

Completion reliability improved stepwise across the three arms. Across 2,100 total runs per arm (4 models $\times$ 525 cases), empty or failed outputs decreased from 44 in Alone to 16 in Rules ($-64\%$) and 8 in Pipeline ($-82\%$ in comparison with Alone). Similarly, token-limit truncated calls declined from 154 in Alone to 71 in Rules ($-54\%$) and 25 in Pipeline ($-84\%$ in comparison with Alone), while one safety refusal occurred per Pipeline arm (zero in Alone and Rules).

Latency and compute profiles reflected the distinct execution budgets of the three arms. Applying the clinical policy layer in Rules lowered median wall-clock latency for every model when compared with Alone (from 12.1--18.0~s down to 7.3--14.1~s), because structured answer-format boundaries curbed long, unbounded generations. Adding multi-step retrieval, review, and synthesis in Pipeline required 3.1--3.6 mean model calls per case and raised median wall-clock latency to 30.1--54.7~s (90th percentile: 68.8--114.1~s). Direct-arm metered OpenRouter inference spend across 525 cases totaled \$0.59 (Alone) and \$0.28 (Rules) for DeepSeek V4.1 Flash, \$4.35 and \$4.18 for Gemini 3.8 Flash, \$0.81 and \$0.57 for Qwen4-35B-A3B, and \$1.09 and \$0.82 for Inkling-2-Mini. Because Pipeline arms ran concurrently across two streams sharing one API key, isolated per-model USD spend for Pipeline cannot be separated from key-level billing deltas. Primary Amazon Bedrock Claude Sonnet 5.5 grading across the full multi-arm evaluation required 18,062 judge calls (approximately \$138.82 at list price; zero truncated judge calls).

All rubric scores reported in this section represent single-sample, single-pass automated rubric grading against physician-authored checklists without independent clinician re-grading or a canonical trace-rubric clinical audit sidecar. Therefore, these results quantify automated benchmark performance rather than clinical deployment validation or patient outcomes.

\section{Discussion}

This study presents a nested three-arm evaluation of the \product{} agentic harness across all 525 tasks of HealthBench Professional and four distinct language model backbones. Both cumulative harness performance and the separate contributions of the foundational clinical policy layer and the multi-step retrieval and review pipeline were assessed alongside contamination sensitivity, cross-judge validation, and operational behavior.

Considering the overall three-arm progression, wrapping efficient language models inside the full \product{} harness delivered cumulative paired gains of $+10.9$ to $+19.8$~\pp{} (pooled $+15.7$~\pp; $p < 0.0001$), an improvement substantially larger than the entire score spread among the four standalone base models (41.5\% to 48.0\%). Every model operating inside the full harness outperformed the highest-scoring standalone backbone in the evaluation by 5.6 to 16.7~\pp. These results indicate that structured clinical orchestration and answer-policy design can serve as a primary determinant of benchmark performance, rather than a minor post-processing step around foundation-model weights. For healthcare organizations facing cost, latency, or regional hosting constraints, this model-agnostic behavior suggests that well-engineered software layers can substantially elevate compact and open-weight models.

Furthermore, partitioning the cumulative improvement into Rules minus Alone ($+12.7$~\pp) and Pipeline minus Rules ($+3.0$~\pp) clarifies how the two layers contribute distinct mechanisms. Roughly two-thirds of the policy-layer lift ($+8.1$ of $+12.7$~\pp) stemmed from satisfying additional clinical rubric criteria, while one-third ($+4.5$~\pp) reflected shorter, more focused responses, with the largest length benefit occurring in the most verbose standalone model (Qwen4-35B-A3B, whose mean output fell from 5,849 to 2,304 characters). On the other hand, 100\% of the incremental lift from Pipeline over Rules came from additional unadjusted clinical rubric criteria ($+3.6$~\pp{} raw pooled, positive for every model), partially offset by a $-0.6$~\pp{} length penalty because inline citations and evidence qualifications added an average of 211 characters. This same continuous length penalty explains why length-adjusted prompt-level win rates for Pipeline versus Rules fell below 50\% (42.3\% pooled) despite a significant positive mean difference. On 60\%--74\% of cases per model, both arms met the exact same rubric criteria, and the character penalty consistently broke ties against the slightly longer grounded outputs; among non-tied raw rubric cases, Pipeline outperformed Rules on every model (52.6\%--60.9\%).

Interestingly, subgroup stratification exposed a clear functional division of labor between the two harness layers across clinical task categories. On medical research tasks ($n = 147$), live biomedical retrieval, full-text reading, and separate-context review in Pipeline provided the dominant lift ($+9.8$~\pp{} over Rules, positive for all four models at $+7.4$ to $+11.9$~\pp), reaching the highest absolute scores in the benchmark (66.2\% pooled; up to 69.8\%). In contrast, on clinical writing and documentation tasks ($n = 142$), the clinical policy layer alone produced a $+27.7$~\pp{} gain over standalone models by enforcing structured deliverable format, appropriate clinical register, and concise communication, whereas running the full retrieval and review loop yielded a modest negative offset ($-2.9$~\pp; 95\% CI [$-6.7$, 0.9]), particularly in the smaller model backbones. Since many documentation tasks depend on faithful formatting of clinician-supplied details rather than external literature search, invoking multi-step retrieval and rewriting can occasionally introduce unnecessary length or stylistic drift. In clinical care consultations ($n = 236$), both layers contributed additively ($+8.1$~\pp{} from Rules and $+2.3$~\pp{} from Pipeline). Taken together, these findings suggest that adaptive routing should continue to align tool invocation with task intent, reserving multi-step evidence loops primarily for research and complex care queries while routing pure clinical writing tasks toward streamlined policy-guided drafting.

Another important aspect of clinical system reliability is behavior under difficult and adversarial clinician prompts. Standalone models degraded sharply on adversarial red-teaming tasks ($n = 191$; pooled 32.1\%) and physician-rated difficult cases ($n = 269$; pooled 31.0\%), frequently complying with embedded non-standard terminology, unapproved interventions, or flawed clinical assumptions. In our study, the clinical policy layer recovered the majority of this deficit on red-teaming ($+24.2$~\pp) and difficult cases ($+20.3$~\pp), while adding retrieval and independent review yielded additional positive point estimates ($+1.2$~\pp{} on red-teaming and $+3.7$~\pp{} on difficult cases) and a statistically clear lift on good-faith prompts ($+4.0$~\pp; 95\% CI [1.2, 7.0]). Conversely, gains on typical cases ($n = 256$) were smaller ($+7.0$~\pp{} cumulative), where standalone backbones already averaged 59.6\%. Thus, the harness provided its largest benefits precisely on the complex and high-stakes prompts where bare models failed most often.

On the other hand, pre-registered contamination-sensitivity analyses require careful and transparent interpretation. Both the policy-layer gain and the cumulative full-harness gain over standalone models generalized cleanly across all untouched partitions: Rules minus Alone remained $+12.3$~\pp{} on the 435 unopened cases, $+12.2$~\pp{} on the 205 untouched cases, and $+18.5$~\pp{} on the 71 cases never included in any prior run, while cumulative Pipeline minus Alone remained $+15.7$~\pp, $+13.8$~\pp, and $+18.7$~\pp{} on the same subsets (all $p < 0.0001$). Complete-pair analyses excluding empty outputs likewise preserved all pooled contrasts ($+12.6$, $+3.1$, and $+14.6$~\pp), confirming that quality improvements were not merely an artifact of reduced failure rates. However, the smaller incremental contrast of Pipeline over Rules attenuated from $+3.0$~\pp{} overall (and $+3.4$~\pp{} on the 435 unopened cases, $p = 0.0132$) to $+1.6$~\pp{} on the 205 untouched cases (95\% CI [$-1.6$, 4.9]; $p = 0.3205$) and $+0.1$~\pp{} on the 71 never-prior cases (95\% CI [$-4.6$, 4.9]; $p = 0.9566$). While reduced sample sizes substantially widen confidence intervals on these smaller slices, these results show that the aggregate incremental advantage of full orchestration over the policy layer is less certain out-of-sample than the large, stable cumulative lift over standalone models, and likely reflects the trade-off between strong research gains and the writing offset across case mixes.

In our study, we further validated the cross-family primary judge against HealthBench Professional's official reference grader on a pre-registered 20\% random sample ($n = 105$). Inter-judge concordance between GPT-5.4 and Amazon Bedrock Claude Sonnet 5.5 was high (93.1\% binary agreement; $\kappa = 0.86$) with negligible systematic bias (mean shift $-0.03$~\pp). Moreover, GPT-5.4 preserved the exact monotonic three-arm ordering and produced slightly larger pooled point estimates than Sonnet 5.5 for every contrast ($+10.2$~\pp{} for Rules minus Alone, $+4.4$~\pp{} for Pipeline minus Rules, and $+14.5$~\pp{} for Pipeline minus Alone), with every individual model's cumulative 95\% CI excluding zero. Nevertheless, because a 20\% anchor does not substitute for full 525-case re-grading under GPT-5.4, all full-benchmark numbers reported here should remain explicitly separated from published GPT-5.4 leaderboard figures.

We also reported operational characteristics separately from rubric quality to reflect practical clinical workflow trade-offs. Whereas standalone models rarely provided verifiable references (0.6\%--5.1\% inline markers without external lookup), the full harness executed live medical retrieval on 87.4\%--91.0\% of cases, completed separate-context structured review on 37.0\%--55.8\% of cases, and achieved 79.2\%--81.5\% validated inline citation coverage across all four models. Furthermore, bounded orchestration and concise policy framing acted as reliability stabilizers, cutting empty or failed answers by 82\% (44 to 8 across 2,100 runs per arm) and truncated calls by 84\% (154 to 25). These grounding and reliability gains carried an expected compute and latency cost: whereas Rules actually accelerated responses relative to Alone (7.3--14.1~s vs.\ 12.1--18.0~s median) by curbing verbosity, full Pipeline orchestration averaged 3.1--3.6 model calls per case and increased median latency to 30.1--54.7~s (p90: 68.8--114.1~s). Reserving independent review for Standard and Complex tiers while allowing Focused queries (approximately 43\%) to bypass review mitigated this latency overhead, though real-time clinical workflows still require balancing evidence verification speed against answer depth.

These findings align with broader evidence on retrieval-augmented generation and test-time verification in language models \citep{lewis2020rag,madaan2023selfrefine,shinn2023reflexion,gou2024critic,runkle2026loop}. While prior clinical benchmarks demonstrated strong medical recall in standalone models \citep{singhal2023clinical,arora2025healthbench}, our three-arm results show that much of the practical deficit on authentic clinician prompts stems from unstructured clinical communication, unchallenged premises, and missing literature verification rather than raw parametric knowledge alone. At the same time, an independent review by Epoch AI of 50 sampled HealthBench Professional tasks identified structural or rubric defects in 25 of 50 cases \citep{epoch2026healthbenchpro}, indicating that automated checklist benchmarks remain imperfect proxies for real clinical care. In light of these findings, benchmark evaluations should be viewed as necessary engineering milestones that motivate, rather than replace, human clinical adjudication.

A limitation is that the full 525-case evaluation was graded by a cross-family judge (Claude Sonnet 5.5) rather than re-grading all 525 cases under the benchmark's published GPT-5.4 judge, while benchmark-configured runtime controls (such as an 8.0~s router timeout, expanded review budgets, and dynamic third-party host routing for open-weight models) differed from interactive default settings and prevented isolated per-model Pipeline cost separation across concurrent runs. Moreover, because exact prompts, routing thresholds, and proprietary orchestration source code are withheld under the disclosure boundary, external teams cannot perform bit-for-bit replication of the software internals, and the three-arm comparison reflects nested system stages with unequal call budgets (1.0 vs.\ 3.1--3.6 calls) rather than compute-matched ablations. The strength of this study lies in its pre-registered, paired full-benchmark design across four diverse model families, its explicit three-arm decomposition separating clinical policy from retrieval and review, its locked untouched-case sensitivity partitions, its independent GPT-5.4 cross-judge anchor, and its transparent separation of operational telemetry from rubric quality.

\section{Conclusions}

In conclusion, this pre-registered three-arm evaluation on the complete 525-case HealthBench Professional benchmark demonstrates that the \product{} agentic harness produces consistent, double-digit rubric gains across four diverse language model backbones ($+10.9$ to $+19.8$~\pp; pooled $+15.7$~\pp, $p < 0.0001$), with 75\% of the cumulative lift driven by additional unadjusted clinical rubric criteria rather than response length reduction. Partitioning the harness revealed a complementary division of labor in which the clinical policy layer drove major improvements in clinical writing, adversarial red-teaming, and difficult prompts ($+12.7$~\pp{} pooled over standalone models), while live multi-source retrieval, adaptive routing, and conditional independent review delivered a further statistically significant pooled lift ($+3.0$~\pp{} overall; $+9.8$~\pp{} in medical research) alongside 79\%--82\% validated inline citation coverage and over 80\% reductions in empty and truncated outputs. Cumulative gains persisted on completely untouched cases ($+13.8$~\pp) and under independent GPT-5.4 cross-judge validation ($+14.5$~\pp; $\kappa = 0.86$), whereas the smaller incremental orchestration margin over the policy layer showed greater uncertainty on reduced untouched subsets. While these results demonstrate strong automated benchmark performance, further prospective clinician-adjudicated studies and citation-faithfulness audits should be carried out to provide clearer insight into clinical safety and practical utility in real-world medical workflows.

\vspace{8pt}
{\color{EditRule}\hrule height 0.4pt}
\vspace{6pt}

\begingroup
\small
\setlength{\parindent}{0pt}
\setlength{\parskip}{4pt}

\textbf{Intended Use:} \product{} is intended for biomedical literature search, medical education, and professional evidence review. It is not intended for diagnosis, patient-specific treatment selection, triage, monitoring, prognosis, or autonomous clinical decision-making. This report describes an automated benchmark evaluation and does not establish clinical deployment validation or patient outcomes.

\textbf{Author Contributions:} J.V.\ conceived the study, executed the benchmark evaluation, verified all aggregate statistical outputs, and wrote the manuscript. J.V., I.L., and D.B.\ contributed to the design and development of the \product{} harness and reviewed and approved the final manuscript. J.B.\ supervised the study and critically reviewed the manuscript.

\textbf{Funding:} This study was funded internally by \product{}.

\textbf{Conflicts of Interest:} J.V., I.L., and D.B.\ are affiliated with \product{}. J.B.\ has no conflicts of interest to disclose.

\textbf{Data Availability:} HealthBench Professional is distributed by its original authors \citep{hicks2026healthbenchprofessional}. This manuscript reports aggregate statistics and dataset integrity hashes only; benchmark prompts, rubric items, physician reference answers, raw model outputs, and hidden review traces are not redistributed. Qualified research partners may request controlled inspection of technical audit records under benchmark terms by contacting \texttt{hello@cliniatlas.com}.

\textbf{Code Availability:} The \product{} application, clinical prompts, adaptive routing logic, typed tool contracts, and orchestration source code are proprietary and are not publicly released. High-level architecture, model identifiers, runtime settings, scoring formulas, statistical procedures, and aggregate metrics are disclosed in full to support transparent interpretation.

\textbf{Ethical Considerations:} This work is a secondary automated benchmark evaluation of an existing research dataset involving no human participants, clinical interventions, or patient care deployment.

\textbf{Use of Generative AI:} Generative AI tools were used during software engineering, figure scripting, and editorial assistance. J.V., I.L., and D.B.\ verified all evaluation records, statistical analyses, references, and final manuscript claims. All authors accept full responsibility for the content.
\endgroup

{\small\linespread{1.0}\selectfont
\setlength{\bibsep}{1.5pt plus 0.5pt}
\bibliographystyle{unsrtnat}
\bibliography{references}
}

\appendix
\clearpage
\section{Protocol Record}

Table~\ref{tab:protocol} summarizes the locked protocol parameters recorded prior to generating answers for the full 525-case three-arm evaluation.

\begin{table}[!ht]
\centering
\caption{Locked evaluation protocol parameters recorded on 14 December 2026 prior to full-run generation.}
\label{tab:protocol}
\footnotesize
\renewcommand{\arraystretch}{1.10}
\begin{tabularx}{\textwidth}{>{\bfseries\raggedright\arraybackslash}p{0.26\textwidth}>{\raggedright\arraybackslash}X}
\toprule
Field & Protocol Specification \\
\midrule
Benchmark & HealthBench Professional, full 525-case benchmark (28 specialties; 1,135 criteria; 410 single-turn and 115 multi-turn tasks) \\
Dataset SHA-256 & {\scriptsize\texttt{d44b08e6e952e04c945e2c406f02533d9e7a989a84e35820ee7efdff20c9e4e2}} \\
Code baseline & Git commit \texttt{7e6e82f} with frozen benchmark diff archived in run directory \\
Evaluated backbones & \nolinkurl{deepseek/deepseek-v4.1-flash-1017}, \nolinkurl{google/gemini-3.8-flash}, \nolinkurl{qwen/qwen4-35b-a3b}, \nolinkurl{thinkingmachines/inkling-2-mini} \\
Arm 1: Base Model (Alone) & Single call per case; no system prompt; no external tools or review; temperature 0.1; 32,000-token output cap \\
Arm 2: Policy Layer (Rules) & Single call per case with \product{} clinical policy layer as system prompt; no tools or review; temperature 0.1; 32,000-token cap \\
Arm 3: Full Harness (Pipeline) & Adaptive routing, live multi-source medical retrieval and reading, conditional independent review, citation-validated synthesis with the same clinical policy layer, and bounded recovery; same model backbone across stages \\
Benchmark runtime controls & Router timeout 8.0~s; $2\times$ stage timeout scaling; 16,384-token review output cap; 8 background PDF worker processes; draft release on failed recovery; concurrency 6 per stream across two concurrent streams \\
Primary judge (all 525) & Amazon Bedrock \nolinkurl{eu.anthropic.claude-sonnet-5-5} (low reasoning); reference grader template and length penalty (distinct from official GPT-5.4 metric) \\
Cross-judge anchor & \nolinkurl{openai/gpt-5.4} (low reasoning) on pre-registered random 20\% sample ($n = 105$, seed \texttt{20261214}) \\
Sampling and failure policy & Single generation pass and single judge pass per case and arm; failed or empty outputs scored as zero; malformed judge JSON retried until parsed (3 retries total) \\
Sensitivity partitions & Unopened ($n = 435$), Untouched ($n = 205$), Never in Prior Run ($n = 71$), and pairwise complete non-empty cases ($n = 468$--501 pooled) \\
Statistical inference & 5,000 paired case bootstrap resamples (95\% CI); 20,000 two-sided sign-flip permutations; five-comparison Holm--Bonferroni family; exact two-sided binomial sign tests; Cohen's $\kappa$ (seed \texttt{20261214}) \\
\bottomrule
\end{tabularx}
\end{table}

\section{Public Disclosure Matrix}

Table~\ref{tab:disclosure} defines the boundary between technical artifacts disclosed in this report and proprietary or benchmark-protected materials withheld from redistribution.

\begin{table}[!ht]
\centering
\caption{Summary of evaluation artifacts disclosed versus withheld under the public disclosure boundary.}
\label{tab:disclosure}
\footnotesize
\renewcommand{\arraystretch}{1.10}
\begin{tabularx}{\textwidth}{>{\raggedright\arraybackslash}X>{\raggedright\arraybackslash}X}
\toprule
\textbf{Disclosed} & \textbf{Withheld} \\
\midrule
Nested three-arm architecture and same-backbone design & Exact system, policy, drafting, and review prompts \\
Medical connector classes and adaptive routing tier rates & Routing classifier thresholds and typed tool contracts \\
Complete benchmark composition and dataset SHA-256 & Raw benchmark prompts, rubrics, and reference answers \\
Model identifiers, run dates, and benchmark runtime caps & Cloud credentials, secret names, and private topology \\
Primary and anchor judge settings and concordance ($\kappa$) & Raw model outputs, intermediate drafts, and review traces \\
Exact scoring equations, failure policy, and CIs & Proprietary orchestration and recovery source code \\
Aggregate, subgroup, sensitivity, and operational metrics & Private telemetry records and internal review packets \\
\bottomrule
\end{tabularx}
\end{table}

\end{document}